\documentclass[11pt]{article}

\usepackage[preprint]{acl}
\usepackage{longtable}
\usepackage{times}
\usepackage{latexsym}
\usepackage{makecell} 
\usepackage{enumitem}
\usepackage{float}
\usepackage{booktabs}
 \usepackage{multirow}
\usepackage[T1]{fontenc}

\usepackage[utf8]{inputenc}

\usepackage{microtype}

\usepackage{inconsolata}

\usepackage{graphicx}

\title{UDGames v1: Verifying the Grammar of User and LLM-Generated Text with Universal Dependencies for Low-Resource Language-Learning Games}

\author{Josh McGiff \\
  TEIC, University of Limerick \\
  \texttt{josh.mcgiff@ul.ie}
  \And
  Derek Hargitt \\
  Independent
  \And
  Nikola S.\ Nikolov \\
  TEIC, University of Limerick
}

\begin{document}
\maketitle
\begin{abstract}
LLMs are fluent in high-resource languages but linguistically unreliable in low-resource ones, which limits applications that depend on correct grammar. We present UDGames v1, an open-source framework that uses Universal Dependencies (UD) as a common layer for verifying LLM-generated and player text. Text is parsed to UD and checked by a rule bank over UPOS tags, morphology, dependency relations and a lexicon. Rules are written from a mixture of pattern mining, grammar references and error analysis on minimal pairs. We contribute a modular, extensible API that allows for additional languages to be added with ease. Additionally, we demonstrate the UDGames framework with UDTelephone, an Unreal Engine 5 language-learning game that we release as an open-source tool. UDTelephone gamifies fetching and returning information in natural language. Language learning is enabled through an integrated word bank, colour-coded words by UPOS and a points system. UDGames evaluation on held-out minimal pairs reveals that the rule bank outperforms existing grammar checking approaches for Irish. A pilot study with an Irish primary-school teacher highlighted UDTelephone as novel for language-learning. Both UDGames and UDTelephone are publicly available\footnote{MIT-licensed UDGames/UDTelephone code and a demonstration video:  \url{https://github.com/JoshMcGiff/UDGames} \\ \url{https://github.com/JoshMcGiff/UDTelephone}}. 

\end{abstract}

\section{Introduction}
Large language models (LLMs) have unlocked new opportunities for computer-assisted language learning \cite{Liu_Zhao_2026}, yet work on lower-resourced languages is still recent and often language-specific \cite{masciolini-etal-2025-multigec,belay-etal-2026-afrilangtutor}, with effort going into language-specific tools rather than extensibility. Solutions such as generated flashcards \cite{zhang-etal-2025-learning}, cloze tests
\cite{katinskaia-etal-2023-linguistic} and illustrations
\cite{chu-etal-2025-ataigi,ward-etal-2025-pragmatic} rarely support open-ended
natural-language use. At the same time, LLMs are less reliable in
low-resource languages \cite{jumelet-etal-2026-multiblimp,mcgiff2025overcomingdatascarcitygenerative}. In a learning tool, poor linguistic competence risks hallucinated or erroneous material, and misjudging a learner's input as right or wrong risks degrading the integrity of the language being learned \cite{song-etal-2024-gee, davis-etal-2024-prompting}.

\begin{figure*}[t]
  \centering
  \includegraphics[width=0.6 \textwidth]{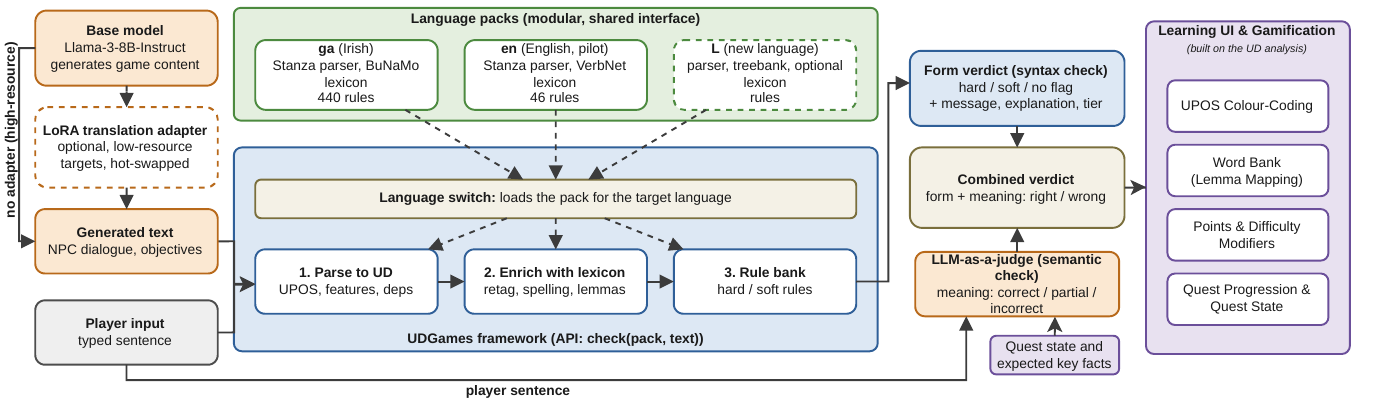}
  \caption{Overview of the UDGames framework. User and LLM-generated text are both parsed to UD, enriched with lexicon context and evaluated on a set of language-specific grammar rules. The combined verdict of syntactic (rule bank) and semantic (LLM-as-a-judge) validation informs the gamified language-learning elements. }
  \label{fig:framework}
\end{figure*}

We introduce \textbf{UDGames}, an
open-source, language-agnostic framework for language-learning games that uses
Universal Dependencies (UD) \cite{10.1162/coli_a_00402} as a shared layer for analysing and verifying text (Figure \ref{fig:framework}). We demonstrate the framework's language flexibility with a high (English) and low-resource (Irish) language. LLM-generated and player-written
sentences are parsed to UD and checked by a rule bank. We define a rule bank as grammar rules derived from a combination of pattern mining, grammar reference and error analysis on minimal pairs. Although the system relies on LLMs for content generation, verification is achieved through deterministic,  interpretable and extensible rule-based checks. 



\begin{figure*}[t]
  \centering
  \includegraphics[width=0.6  \textwidth]{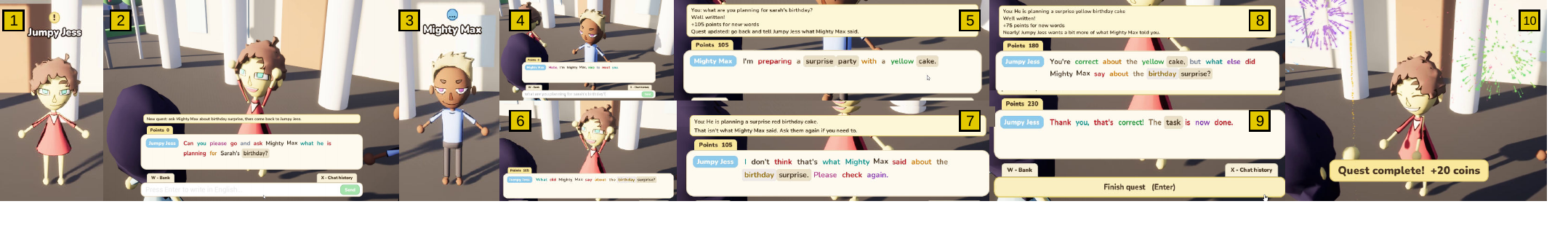}
  \caption{Numbered step-by-step overview of the UDTelephone gameplay loop. An NPC with a quest indicator orders the player to question an informant. The player must question them in natural language. Finally, the player must return to the quest NPC and relay the information with syntactic and semantic precision. }
  \label{fig:comic}
\end{figure*}

We also present \textbf{UDTelephone}, an open-source Unreal Engine~5
game demonstrating the UDGames framework (Figure \ref{fig:comic}). Based on the children's game "Telephone", non-player characters (NPCs) order the player to retrieve and relay information in natural language. UDGames uses a rule bank to verify syntactic correctness, in addition to an LLM-as-a-judge step for checking semantic accuracy. Highlighted errors, either in syntax or semantics, are interpretable due to UDGames providing explanations and examples. Immersive learning is supported by dialogue colour-coded by universal part-of-speech tags, tap-to-query word lookups, a lemma-based word bank with practice games, and points that reward exposure to new words.



Evaluation focuses on the accuracy of the UDGames rule bank approach for grammar checking. For Irish, the UDGames approach is compared with a language-specific grammar checker and an LLM-as-a-judge approach (Llama-3-8B-Instruct). We also evaluate  instruction-tuned translation adapter output in comparison with Irish speakers. Additionally, we conduct a pilot study with an Irish primary school teacher as an expert to assess the language-learning elements and general novelty/utility of the UDTelephone example project.  

Overall, we contribute:
\begin{itemize}
\item \textbf{UDGames v1}, an open-source framework and API that verifies
  player and LLM-generated text with Universal Dependencies;
\item \textbf{Modular language packs} (Irish and English): a parser, lexicon and rule bank behind one interface, so new languages do not require engine changes;
\item \textbf{UDTelephone}, a language-learning game built on UDGames, with a pilot
  study involving an Irish primary school teacher.
\end{itemize}





\section{Related Work}
\subsection{Computer-Assisted Language Learning}
Language-learning systems mostly constrain learner input. For Irish, one study has players identify the pattern that alters a
word \cite{ui-dhonnchadha-etal-2024-empowering,ward-etal-2025-pragmatic}. For
Taiwanese Hokkien, LangLearn and ATAIGI chain translation, speech and image
models into flashcards, quizzes and example sentences
\cite{zhang-etal-2025-learning,chu-etal-2025-ataigi}. Revita generates
exercises with graded hints for Finnish and Russian, but accepts only the
single word in the source text \cite{katinskaia-etal-2023-linguistic}. ALLECS
explains errors for English \cite{qorib-etal-2023-allecs}, and ImmersiveCFL
generates Chinese scenario lessons \cite{yang-etal-2026-immersivecfl}. To our
knowledge, none verifies the grammaticality of a learner's open-ended
production in a low-resource language.

\subsection{LLMs for Immersive Experiences}
Recent work uses LLMs to drive unscripted NPC dialogue and interactive
narrative \cite{mcgrath-etal-2025-echoes,xu-etal-2025-open,wu-etal-2024-instruction},
or uses games to benchmark LLMs
\cite{alyahya-etal-2025-zerosumeval,jansen-cote-2023-textworldexpress}.
Other systems interpret player input: KomParse dependency-parses it into
predicate-argument frames \cite{kluwer-etal-2010-talking}, and KuiLeiXi
rejects input too similar to a plot goal \cite{xi-etal-2021-kuileixi}. None
assesses the quality of the player's language. 

\subsection{Enriching LLMs with UD}
Several studies enrich LLM inputs with UD context. For example, UD parses in
prompts for low-resource Coptic-to-English translation
\cite{purushothama-etal-2026-syntax}, or UD prompting, fine-tuning and
syntax-modulated attention for cross-lingual paraphrase identification
\cite{li-peng-2026-continued}. Both use UD to improve a model's output on
static sentence-level tasks.

\section{UDGames Implementation}

\subsection{Component Overview}

\paragraph{Pipeline.} UDGames separates generation from verification. An
LLM generates game content in a high-resource language, and in the case of a low-resource language, the high-resource output is translated to the target language with a LoRA adapter \cite{hu2021loralowrankadaptationlarge} on a shared base model, swapped in at runtime. The resulting text, and every player input is parsed to UD, enriched with a lexicon, and checked by a rule bank. For example, we demonstrate how English generated game content can be translated to Irish, parsed with Stanza \cite{qi-etal-2020-stanza}, enriched with BuNaMo \cite{mechura-2014-irish} as a morphological lexicon, and verified with our mined rule bank. Additionally, an LLM-as-a-judge step can be included to flag semantic problems
that rules miss, as seen in Section \ref{sec:UDTelephone} for the example project.

\paragraph{Rules and Verdicts.} A rule is a pattern in relation to UPOS, features, dependency relations and lexicon lookups. Each rule returns a \emph{hard}
 (the sentence is wrong) or \emph{soft} verdict (uncertain, shown only as
a hint for ambiguous cases). Grammar rules are derived by mining grammatical patterns from treebanks, grammar references and minimal pair datasets for a  target language. For example, to find which prepositions cause initial mutation, we count how
often the noun after each preposition is lenited, eclipsed or unchanged in the Irish Dependency Treebank \cite{lynn-foster-2016-universal}, using its gold mutation features (\emph{i} `in' + eclipsis holds in 1,133 of
1,135 cases (99.8\%). Rule banks are validated on a held out sample of the minimal pair dataset (Section~\ref{sec:eval}). Each rule bank rule carries a one-sentence explanation of the rule. For Irish, the IDT and Irish-BLiMP \cite{mcgiff-etal-2026-irish} linguistic resources are used for rule bank creation. 


\paragraph{Language Packs.} A pack is a folder with a manifest and, optionally, declarative YAML rules, Python rule functions, and an adapter that supplies language-specific services such as morphological lookup. The checker is exposed as a Python function and an HTTP service. We release an Irish (440 rules, organised by Irish-BLiMP phenomenon) and an English pack (46 rules, organised by BLiMP's features) \cite{10.1162/tacl_a_00321}. Packs are designed so that a new language, or a community contribution, can be added without changing the engine.

\subsection{Methodology}
This section details the steps involved with adding Irish and English language support to UDGames.


\paragraph{Reviewing Language Resources.} Adding a language starts with assessing existing linguistic resources for it. Ideally, a new language needs a UD parser and a treebank, optionally a lexicon, and, for low-resource languages, translation pairs to train the adapter. Rules need the first four; evaluation needs the
benchmark; generation in a target low-resource language needs the translation pairs.  We find that a lexicon can help mitigate against erroneous UD tagging (e.g. grammatical homonyms) or when the parser has not seen a particular term. We select Stanza as the parser for both languages. For Irish, we use BuNaMo as a lexicon, IDT as a treebank, Gramadóir\footnote{\url{https://cadhan.com/gramadoir/}} as an existing grammar checker for Irish, the Irish-BLiMP dataset as a minimal pair benchmark and datasets listed in the SemiAdapt \cite{mcgiff-nikolov-2026-semiadapt} study for Irish translation pairs. For English, we use VerbNet \cite{Kipper2008} as a lexicon, UD English-EWT \cite{silveira-etal-2014-gold} and UD English-GUM as treebanks \cite{Zeldes2017} and BLiMP for minimal pairs. 


\paragraph{Rule Bank Development.} Rules are derived from three sources. Seventy-two
word-order and eighty-two mutation rules were mined from the IDT training set. The remaining rules were created by hand from a mixture of grammar references and error analysis on the held out development set of minimal pairs. That is, the rule bank is run on the development pairs, the
misses and false positives are analysed, rules are adjusted and are validated against correct IDT text. A rule is given a "hard" flag if it fires
on none of the 4{,}456 correct IDT training and development sentences. A
further 27 rules were written after inspecting validation errors and are
reported separately. English rule bank development follows the same method on the BLiMP development split.

\paragraph{Evaluation Protocol.} Given that rule bank development scores are in-sample, we evaluate both rule banks on held out minimal pair test sets, and for Irish, compare with Gramadóir and LLM-as-a-judge (Llama-3-8B-Instruct) grammar checking. We report the results of the rule bank evaluation in Table \ref{tab:baselines} and provide error analysis in Section \ref{sec:benchmark-noise}. 





\paragraph{Creating an Extensible API.}
UDGames separates grammar checking from the game. A single call,
\texttt{check(pack, text)}, parses the text with the pack's parser, re-tags it
with the lexicon, and runs the pack's rules, with no LLM call. It returns a
verdict (\emph{error}, \emph{hint} or \emph{ok}) and a list of flags, each with
the rule that fired, its level (hard or soft), its difficulty tier, a message
and an explanation, plus the pack version so results can be reproduced. The
call works from Python, the command line, or over HTTP: \texttt{udgames serve
<pack>} runs a server on the Python standard library alone, with
\texttt{POST /check} and \texttt{GET /health}, and several languages run as
several processes on different ports. Because the interface is plain JSON, a
game engine, server-side code or \texttt{curl} can all use it. The game decides
what each flag costs, and supporting a new language means writing a new pack;
the engine, the API and the game are unchanged.

\section{Example System: UDTelephone}
\label{sec:UDTelephone}
UDTelephone is an Unreal Engine 5 (UE5) role-playing game built on UDGames, loosely based on the children's game ``Telephone''. The player practises a language by carrying messages between non-player characters (NPCs). An NPC generates a question or information that the player must retrieve from an informant. The player subsequently must report back to the original NPC with the newfound information. Successfully relaying the information with correct syntax and without semantic drift is the only way to progress. English and Irish are the main languages of the demo, although it can be extended with ease to other languages using the modular UDGames framework. 

\paragraph{Objective and Dialogue Generation.} A base LLM (Llama-3-8B-Instruct) is used to manage the core mechanics of the game. That is, a UE5 script sends a request to the base LLM with a randomly selected quest and informant NPC, along with their "personality attributes". The base model subsequently generates a quest objective based on the NPC context and populates the NPCs with their initial dialogue. If the target language is a low-resource language, it gets translated by hot-swapping the translation adapter into the base model at run-time. The UDGames rule bank is used to verify the correctness of any generated dialogue. Flagged errors result in repeated objective generation or paraphrasing of the erroneous text.  

\paragraph{User Input Verification.} \emph{Form:} every sentence the player
inputs goes through UDGames (parse, lexicon retagging, spelling, rule bank). It
passes if it has no spelling errors and no hard failures; soft flags are only
hints. A failing sentence earns nothing, and the NPC produces a visually confused animation before asking for it again while
the panel shows each rule's message and explanation. \emph{Content:} the game
knows the quest state, so a judge model gives one verdict (correct, partial or
incorrect) for each meaning the game lists as plausible, backed by a keyword
check on the quest's key facts. Neither layer overrides the other (i.e. a
well-formed but wrong report earns word points but does not finish the quest).





\paragraph{Reusing the Analysis.} The UD analysis that verifies sentences also
drives the learning interface. Words in NPC dialogue are coloured by UPOS tag. For example, in Irish, an adjective takes the colour of its head noun's gender, so agreement is
visible before the player must produce it. Tapping a word shows its
translation and grammatical information. Words are filed in the word bank under their lemma, so every inflected form of a verb counts
towards its root. For example, \textit{chuaigh} (went) and \textit{téann} (goes) both count as
\textit{téigh} (to go). The word bank also rewards the player for using different tenses and moods for a given verb.

\paragraph{Gamification.} A quest involves using natural language to collect information. That is, the player must
ask the right question, understand the answer and report its key facts in
their own words. Points favour
producing language over recognising it: a first tap on a word earns 5; its
first use in a sentence 15; and a verb in a new tense or mood 10.
Coins are earned for each key fact reported and for fully mastering a word
in a library of multiple-choice, typed-recall and flashcard practice. NPCs
can differ in register and language difficulty. When a sentence fails the check, the NPC looks
confused and asks again, and for a partially correct input, it asks for the missing
facts.

\section{UDGames Evaluation}
\label{sec:eval}
UDGames is evaluated on its rule bank performance in comparison with existing tools and the base LLM for grammar checking. Additionally, we investigate the effect of translating high-resource language game content into a low-resource language, and the effect of benchmark noise on rule bank coverage.
\begin{table}[t]
\centering
\tiny
\setlength{\tabcolsep}{2pt}
\textbf{(a) Detection}\\[2pt]
\begin{tabular}{l cc @{\hspace{8pt}} cc}
\toprule
 & \multicolumn{2}{c}{\textbf{Dev} (755 pairs)} & \multicolumn{2}{c}{\textbf{Val} (259 pairs)} \\
\cmidrule(lr){2-3} \cmidrule(lr){4-5}
\textbf{System} & Pair acc.\ (\%) & FP (\%) & Pair acc.\ (\%) & FP (\%) \\
\midrule
UDGames v1         & 86.5 \scriptsize(83.9--88.7) & 3.2  & 58.7 \scriptsize(52.6--64.5) & 8.1  \\
UDGames v2         & 85.4 \scriptsize(82.7--87.8) & 4.1  & 72.6 \scriptsize(66.9--77.7) & 3.5  \\
Gramad\'oir, all messages        & 47.5 \scriptsize(44.0--51.1) & 18.5 & 45.9 \scriptsize(40.0--52.0) & 18.5 \\
Gramad\'oir, grammar only        & 35.4 \scriptsize(32.0--38.8) & 7.0  & 32.0 \scriptsize(26.7--38.0) & 5.4  \\
Llama-3-8B, single               & 16.6 \scriptsize(14.1--19.4) & 49.3 & 20.5 \scriptsize(16.0--25.8) & 49.4 \\
Llama-3-8B, forced & 34.6 \scriptsize(31.3--38.0) & 65.4 & 34.7 \scriptsize(29.2--40.7) & 65.3 \\
\bottomrule
\end{tabular}

\textbf{(b) Feedback} (110 development set pairs, 10 per phenomenon)\\[2pt]
\begin{tabular}{@{}lccc@{}}
\toprule
 & \textbf{UDGames v2} & \textbf{Gramad\'oir} (all) & \textbf{Llama-3-8B} (explain) \\
\midrule
Bad sentence gets feedback (\%)              & 92 & 60 & 99 \\
\quad points at the changed word (\%)        & 84 & 52 & 49 \\
\quad gives the correct form (\%)            & 47 & 4  & 12 \\
Good sentence gets feedback (\%)             & 5  & 23 & 94 \\
\midrule
Median message length (words)                & 21 & 4  & 34 \\
\bottomrule
\end{tabular}
\caption{Irish BLiMP results.
\textbf{(a)} Pair accuracy: the ungrammatical sentence is flagged and the grammatical one is not; Wilson 95\%
intervals in brackets. Forced choice
counts a pair right only if right in both orders. Scores after label review are in Table~\ref{tab:label-review}.
\textbf{(b)} Feedback on 110 development set pairs, scored against the words that differ within each pair.}
\label{tab:baselines}
\end{table}

\paragraph{Detection.}
On Irish-BLiMP pairs the rule bank detects more errors than both baselines
(Table~\ref{tab:baselines}), but the gap on held-out pairs is smaller than the
development set scores suggest.  An initial version (v1), involved creating rules on the held out development set. 58.7\% is scored on the held out validation set against 45.9\% for Gramadóir. A second version (v2) reaches 72.6\% but was written after inspecting validation set errors, so it is not strictly held out. However, the presence of ambiguous pairs (see Section \ref{sec:benchmark-noise}) justified a single pass to ensure the labels were precise. Gramadóir is a
general-purpose Irish grammar checker that also reports unknown and
non-standard words. These lexical messages flag 18.5\% of correct, grammatical
sentences. However, filtering Gramadóir for grammar messages alone lowers this to 5.4\% on the validation set but
also its pair accuracy to 32.0\%. Llama-3-8B-Instruct, the model that generates the game logic and NPC dialogue, prefers the
grammatical sentence in both orders on only 34.7\% of pairs. This is a single zero-shot prompt on an 8B model,
so we claim only that this locally runnable model, as prompted, cannot
reliably judge Irish grammar. The bank is most reliable on verb morphology (90.1\%) and least reliable on adverbs (52.6\%) and clause structure (55.3\%). In comparison, the English UDGames rule bank achieves a considerably higher pair accuracy (86.6\%) with a lower false positive rate (2.7\%) on a larger validation set (n=16,750). Extended evaluation and error analysis are in Appendix~\ref{sec:appendix}.


\paragraph{Feedback.}
Detection accuracy understates the difference between the systems, as a flag
is only useful if it describes the error. On 110 development pairs
(Table~\ref{tab:baselines}), the UDGames feedback on the ungrammatical
sentence points at the changed word in 84\% of pairs and is a grammar message
in 92\%. Its messages (median 21 words) name the trigger and target, and
they give the correct form in 47\% of pairs. It gives feedback on the
correct, grammatical sentence in only 5\%. Gramadóir's feedback on the ungrammatical sentence points at the changed
word in 52\% of pairs and is a grammar message in 44\%. Its messages are short
(median 4 words, e.g.\ ``Lenition missing'') and give the correct form in 4 of
105 applicable pairs. It also gives feedback on the grammatical sentence in
23\% of pairs. We also asked Llama to explain each verdict (the wrong word, the rule broken
and a correction). It flagged 99\% of ungrammatical sentences but also 94\%
of correct, grammatical ones. Reading 30 explanations by hand, only 1 of 20 for correctly
flagged ungrammatical sentences named the error and corrected it; 11 pointed
at the right place but cited a rule that does not apply or exist; and 8
blamed the wrong word, often inventing word forms. All 10 explanations for
grammatical sentences described an error that does not exist.

\paragraph{Benchmark Noise.}
\label{sec:benchmark-noise}
Error analysis of the rule bank also showed how sentence-level scoring
interacts with Irish-BLiMP's design. The benchmark was validated by phenomenon, which suits its purpose of comparing models across particular phenomena. However, a rule
bank is scored on and concerned with each individual pair, so a gold-label error counts as a miss. We manually reviewed the pairs the bank
got wrong (144 dev, 97 val). Ambiguous pairs, where the ungrammatical sentence
is acceptable on another reading, make up 9.5\% of the development and 12.0\% of the validation set, but half of the development set failures and a third of the validation set failures. In a few
pairs the grammatical sentence is incorrect (label errors: 13 dev, 5 val)
or the labels are reversed (swapped: 4, 2). Removing the ambiguous and
mislabelled pairs raises held-out v1 accuracy from 58.7\% to 70.0\% on the validation set and lowers development set false positives from 3.2\% to 1.4\%.
Gramadóir shows the same pattern, rising from 46\% to about 54\% on the
same subset.

\paragraph{Translation Performance.}
We wrote 100 English NPC lines across the game's dialogue types, with reference
Irish translations checked by two fluent speakers, who found no grammatical errors (4
lines were marked for dialect or naturalness only). The LoRA adapter's output is
close to these references (chrF 81.2, BLEU 67.5; 38 identical). On the correct
references the rule bank raised hard flags on 2 sentences (2\%), both verbless
phrases such as \textit{Cad as duit?}. On the adapter output it raised 4: two genuine errors
(\textit{mo iníon} for \textit{m'iníon}, \textit{chuig mé} for
\textit{chugam}) and two false alarms. The game's retry loop, which rephrases
and retranslates flagged lines, cleared three flags but fixed neither error:
it replaced correct lines with worse ones (\textit{Cén aois thú?} became
\textit{Luaigh d'aois}, `State your age') and changed the meaning of a third.


\section{UDTelephone Human Validation}
We enlisted an Irish primary school teacher qualified to teach Irish to play UDTelephone for an hour and then review it.
This is a preliminary qualitative review by one expert, not a formal user study.

\paragraph{Learning and Gamification.}
She liked the UPOS colour-coding and the rewards for interacting with new
words and their variations, describing them as effective learning mechanics. She felt the word
bank and its memorisation games slowed the otherwise fast pace of the game and suited both playing and studying. She found the consistent correction helpful, and trying to avoid mistakes to maximise the score was entertaining. She had not come across a language-learning game
built on natural-language interaction with NPCs. In her experience, puzzle and memory games are the norm, and existing solutions are constrained to materials (e.g. stories and environments) created by
educational services. She found UDTelephone to be broader, less rigid, and more engaging, and agreed that a gossip- or rumour-based variant would be particularly compelling.

\paragraph{Barriers.}
She found the game to be a lot at once for complete beginners and for people
who do not play games. She noted that: a tutorial is needed to explain the first-time word
rewards and the UPOS colour coding; words should be introduced more slowly at the
start for beginners; and sentences that carry several pieces of information should be
saved for higher difficulty. She indicated that mouse and keyboard controls are hard for children and non-gamers, and consequently recommended touch or controller input, and noted that movement could be smoother. She found that looking up words and replying became
second nature after about half an hour. Translating a key fact back and forth sometimes introduces synonyms for the same word, which caused some confusion.

\paragraph{Implications.}
This feedback points to concrete changes: a tutorial, slower vocabulary introduction
for beginners, difficulty that scales the amount of information per
sentence, alternative input devices, and consistent terms for key facts
across translation. We leave these changes, and a broader user study with language learners, as future work. A user study would also enable the collection of learner errors and could consequently help to improve parsing of learner inputs.

\section{Conclusion}
We present UDGames v1, comprising (i) an open-source framework and API that verifies LLM-generated and player text with Universal Dependencies, (ii) a modular rule bank with an Irish and English language pack, and (iii) UDTelephone, a language-learning game built on it. The UDGames API is designed to be language-agnostic since a language is added as a pack containing rules, a parser and a lexicon, and the LLM is
adapted to it with a swappable adapter. On Irish-BLiMP the rule bank detects more
errors than the Gramadóir and Llama-3-8B-Instruct baselines (73\%), and its feedback names the changed word in 84\% of pairs,
against 52\% for Gramadóir. A preliminary qualitative review from a primary school teacher found UDTelephone engaging and its correction helpful, and identified
onboarding and controls as the main barriers for beginners. 
Future work includes a user study with language learners, speech input and
synthesis, easier onboarding, dialect- or style-specific adapters using AutoAdapt \cite{mcgiff2026autoadaptautomaticdomaindiscovery}, and packs for
more languages contributed by the community.

\section*{Acknowledgements}
We thank: Joakim Nivre for advice and feedback on an earlier
draft; Niamh McGiff for creating the characters; and Pierce O’Rahilly for producing the music. This publication has emanated from research
conducted with the financial support of Taighde
Éireann under Grant number
18/CRT/6223.


\section*{Ethics and Broader Impact}

UDGames is meant to protect the integrity of the language being learned, but
it can still fail. A rule bank has false positives and misses (Section~5),
so a learner may be told a correct sentence is wrong or be shown a mistake as
correct. Low-resource language support also depends on machine translation
from a small open model, so generated Irish may contain errors or favour one
dialect or style, which could mislead learners or narrow the variety they see.
We reduce this with the rule bank, a round-trip vocabulary check, and checks
that a quest's key facts keep their meaning, but these do not remove the risk.
Soft flags are shown only as hints for this reason, and we do not claim the
system replaces a teacher or a fluent speaker.

UDTelephone has been reviewed by one primary-school teacher and has not yet been tested with learners. We therefore present it as a prototype and
not as a validated teaching tool, and we recommend expert review before
classroom use. No personal data is collected beyond the text a player types,
and the game runs locally on one consumer GPU.

Given that the framework needs only a parser, a treebank and a rule bank, it may
help communities with few language technology resources build checked learning
tools. We have shown this only for Irish and English, so whether
it transfers to other, less-resourced languages remains to be tested. Local
deployment keeps the system usable offline and avoids sending learners' text
to a remote service.


\bibliography{custom}

@inproceedings{ui-dhonnchadha-etal-2024-empowering,
    title = "Empowering Adaptive Digital Game-Based Language Learning for Under-Resourced Languages Through Text Analysis",
    author = "U{\'i} Dhonnchadha, Elaine  and
      Bruen, Sally  and
      Xu, Liang  and
      Ward, Monica",
    editor = "Madge, Chris  and
      Chamberlain, Jon  and
      Fort, Karen  and
      Kruschwitz, Udo  and
      Lukin, Stephanie",
    booktitle = "Proceedings of the 10th Workshop on Games and Natural Language Processing @ {LREC}-{COLING} 2024",
    month = may,
    year = "2024",
    address = "Torino, Italia",
    publisher = "ELRA and ICCL",
    url = "https://aclanthology.org/2024.games-1.2/",
    pages = "6--13"
}

@inproceedings{ward-etal-2025-pragmatic,
    title = "A Pragmatic Approach to Using Artificial Intelligence and Virtual Reality in Digital Game-Based Language Learning",
    author = "Ward, Monica  and
      Xu, Liang  and
      U{\'i} Dhonnchadha, Elaine",
    editor = "Davis, Brian  and
      Fransen, Theodorus  and
      Dhonnchadha, Elaine U{\'i}  and
      Walsh, Abigail",
    booktitle = "Proceedings of the 5th {C}eltic Language Technology Workshop",
    month = jan,
    year = "2025",
    address = "Abu Dhabi [Virtual Workshop]",
    publisher = "International Committee on Computational Linguistics",
    url = "https://aclanthology.org/2025.cltw-1.3/",
    pages = "27--34"
}

@inproceedings{katinskaia-etal-2023-linguistic,
    title = "Linguistic Constructs Represent the Domain Model in Intelligent Language Tutoring",
    author = "Katinskaia, Anisia  and
      Hou, Jue  and
      Vu, Anh-duc  and
      Yangarber, Roman",
    editor = "Croce, Danilo  and
      Soldaini, Luca",
    booktitle = "Proceedings of the 17th Conference of the {E}uropean Chapter of the {A}ssociation for {C}omputational {L}inguistics: System Demonstrations",
    month = may,
    year = "2023",
    address = "Dubrovnik, Croatia",
    publisher = "Association for Computational Linguistics",
    url = "https://aclanthology.org/2023.eacl-demo.16/",
    doi = "10.18653/v1/2023.eacl-demo.16",
    pages = "136--144"
}

@inproceedings{zhang-etal-2025-learning,
    title = "Learning Low-Resource Languages Through {NLP}-Driven {F}lashcards: A Case Study of Hokkien in Language Learning Applications",
    author = "Zhang, Tai  and
      Yang, Lucie  and
      Chen, Erin  and
      Riani, Karen  and
      Zipf, Jessica  and
      Shimabukuro, Mariana  and
      Lee, En-Shiun Annie",
    editor = "Dziri, Nouha  and
      Ren, Sean (Xiang)  and
      Diao, Shizhe",
    booktitle = "Proceedings of the 2025 Conference of the Nations of the {A}mericas Chapter of the {A}ssociation for {C}omputational {L}inguistics: Human Language Technologies (System Demonstrations)",
    month = apr,
    year = "2025",
    address = "Albuquerque, New Mexico",
    publisher = "Association for Computational Linguistics",
    url = "https://aclanthology.org/2025.naacl-demo.26/",
    doi = "10.18653/v1/2025.naacl-demo.26",
    pages = "303--312",
    ISBN = "979-8-89176-191-9"
}

@inproceedings{chu-etal-2025-ataigi,
    title = "{ATAIGI}: An {AI}-Powered Multimodal Learning App Leveraging Generative Models for Low-Resource {T}aiwanese Hokkien",
    author = "Chu, Yun-Hsin  and
      Zhu, Shuai  and
      Hung, Shou-Yi  and
      Lin, Bo-Ting  and
      Lee, En-Shiun Annie  and
      Tsai, Richard Tzong-Han",
    editor = "Dziri, Nouha  and
      Ren, Sean (Xiang)  and
      Diao, Shizhe",
    booktitle = "Proceedings of the 2025 Conference of the Nations of the {A}mericas Chapter of the {A}ssociation for {C}omputational {L}inguistics: Human Language Technologies (System Demonstrations)",
    month = apr,
    year = "2025",
    address = "Albuquerque, New Mexico",
    publisher = "Association for Computational Linguistics",
    url = "https://aclanthology.org/2025.naacl-demo.2/",
    doi = "10.18653/v1/2025.naacl-demo.2",
    pages = "11--19",
    ISBN = "979-8-89176-191-9"
}

@inproceedings{yang-etal-2026-immersivecfl,
    title = "{I}mmersive{CFL}: Multi-Agent Learning Path Generation for Scenario-Oriented {C}hinese Language Learning",
    author = "Yang, Shanghui  and
      Wu, Zhixuan  and
      Zeng, Yanan  and
      He, Feixiang  and
      Wang, Chunyang  and
      Qian, Weining",
    editor = "Agrawal, Sweta  and
      Abad, Alberto",
    booktitle = "Proceedings of the 2026 Conference on Empirical Methods in Natural Language Processing: System Demonstrations",
    month = oct,
    year = "2026",
    address = "Budapest, Hungary",
    publisher = "Association for Computational Linguistics",
    url = "https://aclanthology.org/2026.emnlp-demos.75/",
    doi = "10.18653/2026.emnlp-demos.75",
    pages = "796--805",
    ISBN = "979-8-89176-461-3"
}

@inproceedings{qorib-etal-2023-allecs,
    title = "{ALLECS}: A Lightweight Language Error Correction System",
    author = "Qorib, Muhammad Reza  and
      Moon, Geonsik  and
      Ng, Hwee Tou",
    editor = "Croce, Danilo  and
      Soldaini, Luca",
    booktitle = "Proceedings of the 17th Conference of the {E}uropean Chapter of the {A}ssociation for {C}omputational {L}inguistics: System Demonstrations",
    month = may,
    year = "2023",
    address = "Dubrovnik, Croatia",
    publisher = "Association for Computational Linguistics",
    url = "https://aclanthology.org/2023.eacl-demo.32/",
    doi = "10.18653/v1/2023.eacl-demo.32",
    pages = "298--306"
}

@inproceedings{mcgrath-etal-2025-echoes,
    title = "Echoes of Others: Real-Time {LLM} Dialogue Generation for Immersive {NPC} Interaction",
    author = "McGrath, James  and
      Lorandi, Michela  and
      Belz, Anya",
    editor = "Flek, Lucie  and
      Narayan, Shashi  and
      Phương, L{\^e} Hồng  and
      Pei, Jiahuan",
    booktitle = "Proceedings of the 18th International Natural Language Generation Conference: System Demonstrations",
    month = oct,
    year = "2025",
    address = "Hanoi, Vietnam",
    publisher = "Association for Computational Linguistics",
    url = "https://aclanthology.org/2025.inlg-demos.1/",
    pages = "1--2"
}

@inproceedings{xu-etal-2025-open,
    title = "Open-Theatre: An Open-Source Toolkit for {LLM}-based Interactive Drama",
    author = "Xu, Tianyang  and
      Wu, Hongqiu  and
      Wu, Weiqi  and
      Zhao, Hai",
    editor = {Habernal, Ivan  and
      Schulam, Peter  and
      Tiedemann, J{\"o}rg},
    booktitle = "Proceedings of the 2025 Conference on Empirical Methods in Natural Language Processing: System Demonstrations",
    month = nov,
    year = "2025",
    address = "Suzhou, China",
    publisher = "Association for Computational Linguistics",
    url = "https://aclanthology.org/2025.emnlp-demos.31/",
    doi = "10.18653/v1/2025.emnlp-demos.31",
    pages = "453--460",
    ISBN = "979-8-89176-334-0"
}

@inproceedings{wu-etal-2024-instruction,
    title = "Instruction-Driven Game Engine: A Poker Case Study",
    author = "Wu, Hongqiu  and
      Liu, Xingyuan  and
      Wang, Yan  and
      Zhao, Hai",
    editor = "Hernandez Farias, Delia Irazu  and
      Hope, Tom  and
      Li, Manling",
    booktitle = "Proceedings of the 2024 Conference on Empirical Methods in Natural Language Processing: System Demonstrations",
    month = nov,
    year = "2024",
    address = "Miami, Florida, USA",
    publisher = "Association for Computational Linguistics",
    url = "https://aclanthology.org/2024.emnlp-demo.51/",
    doi = "10.18653/v1/2024.emnlp-demo.51",
    pages = "507--519"
}

@inproceedings{alyahya-etal-2025-zerosumeval,
    title = "{Z}ero{S}um{E}val: An Extensible Framework For Scaling {LLM} Evaluation with Inter-Model Competition",
    author = "Alyahya, Hisham Abdullah  and
      Khan, Haidar  and
      Alnumay, Yazeed  and
      Bari, M Saiful  and
      Yener, Bulent",
    editor = "Mishra, Pushkar  and
      Muresan, Smaranda  and
      Yu, Tao",
    booktitle = "Proceedings of the 63rd Annual Meeting of the {A}ssociation for {C}omputational {L}inguistics (Volume 3: System Demonstrations)",
    month = jul,
    year = "2025",
    address = "Vienna, Austria",
    publisher = "Association for Computational Linguistics",
    url = "https://aclanthology.org/2025.acl-demo.33/",
    doi = "10.18653/v1/2025.acl-demo.33",
    pages = "340--350",
    ISBN = "979-8-89176-253-4"
}

@inproceedings{kluwer-etal-2010-talking,
    title = "Talking {NPC}s in a Virtual Game World",
    author = {Kl{\"u}wer, Tina  and
      Adolphs, Peter  and
      Xu, Feiyu  and
      Uszkoreit, Hans  and
      Cheng, Xiwen},
    editor = {K{\"u}bler, Sandra},
    booktitle = "Proceedings of the {ACL} 2010 System Demonstrations",
    month = jul,
    year = "2010",
    address = "Uppsala, Sweden",
    publisher = "Association for Computational Linguistics",
    url = "https://aclanthology.org/P10-4007/",
    pages = "36--41"
}

@inproceedings{xi-etal-2021-kuileixi,
    title = "{K}ui{L}ei{X}i: a {C}hinese Open-Ended Text Adventure Game",
    author = "Xi, Yadong  and
      Mao, Xiaoxi  and
      Li, Le  and
      Lin, Lei  and
      Chen, Yanjiang  and
      Yang, Shuhan  and
      Chen, Xuhan  and
      Tao, Kailun  and
      Li, Zhi  and
      Li, Gongzheng  and
      Jiang, Lin  and
      Liu, Siyan  and
      Zhao, Zeng  and
      Huang, Minlie  and
      Fan, Changjie  and
      Hu, Zhipeng",
    editor = "Ji, Heng  and
      Park, Jong C.  and
      Xia, Rui",
    booktitle = "Proceedings of the 59th Annual Meeting of the {A}ssociation for {C}omputational {L}inguistics and the 11th International Joint Conference on Natural Language Processing: System Demonstrations",
    month = aug,
    year = "2021",
    address = "Online",
    publisher = "Association for Computational Linguistics",
    url = "https://aclanthology.org/2021.acl-demo.21/",
    doi = "10.18653/v1/2021.acl-demo.21",
    pages = "175--184"
}

@inproceedings{jansen-cote-2023-textworldexpress,
    title = "{T}ext{W}orld{E}xpress: Simulating Text Games at One Million Steps Per Second",
    author = "Jansen, Peter  and
      C{\^o}t{\'e}, Marc-Alexandre",
    editor = "Croce, Danilo  and
      Soldaini, Luca",
    booktitle = "Proceedings of the 17th Conference of the {E}uropean Chapter of the {A}ssociation for {C}omputational {L}inguistics: System Demonstrations",
    month = may,
    year = "2023",
    address = "Dubrovnik, Croatia",
    publisher = "Association for Computational Linguistics",
    url = "https://aclanthology.org/2023.eacl-demo.20/",
    doi = "10.18653/v1/2023.eacl-demo.20",
    pages = "169--177"
}

@inproceedings{purushothama-etal-2026-syntax,
    title = "Syntax as a Rosetta Stone: {U}niversal {D}ependencies for In-Context {C}optic Translation",
    author = "Purushothama, Abhishek  and
      Thronson, Emma  and
      Guo, Alexia  and
      Zeldes, Amir",
    editor = "Liakata, Maria  and
      Moreira, Viviane P.  and
      Zhang, Jiajun  and
      Jurgens, David",
    booktitle = "Findings of the {A}ssociation for {C}omputational {L}inguistics: {ACL} 2026",
    month = jul,
    year = "2026",
    address = "San Diego, California, United States",
    publisher = "Association for Computational Linguistics",
    url = "https://aclanthology.org/2026.findings-acl.1803/",
    doi = "10.18653/v1/2026.findings-acl.1803",
    pages = "36176--36195",
    ISBN = "979-8-89176-395-1"
}

@inproceedings{li-peng-2026-continued,
    title = "On the Continued Value of {U}niversal {D}ependencies in the Era of Large Language Models",
    author = "Li, Wenxi  and
      Peng, Jingyu",
    editor = "Liakata, Maria  and
      Moreira, Viviane P.  and
      Zhang, Jiajun  and
      Jurgens, David",
    booktitle = "Proceedings of the 64th Annual Meeting of the {A}ssociation for {C}omputational {L}inguistics (Volume 1: Long Papers)",
    month = jul,
    year = "2026",
    address = "San Diego, California, United States",
    publisher = "Association for Computational Linguistics",
    url = "https://aclanthology.org/2026.acl-long.803/",
    doi = "10.18653/v1/2026.acl-long.803",
    pages = "17650--17662",
    ISBN = "979-8-89176-390-6"
}

@article{Liu_Zhao_2026, title={A scoping review of AI-mediated informal language learning: Mapping out the terrain and identifying future directions}, volume={38}, DOI={10.1017/S0958344025100359}, number={1}, journal={ReCALL}, author={Liu, Guangxiang Leon and Zhao, Xian}, year={2026}, pages={111–130}}

@inproceedings{masciolini-etal-2025-multigec,
    title = "The {M}ulti{GEC}-2025 Shared Task on Multilingual Grammatical Error Correction at {NLP}4{CALL}",
    author = {Masciolini, Arianna  and
      Caines, Andrew  and
      De Clercq, Orph{\'e}e  and
      Kruijsbergen, Joni  and
      Kurfal{\i}, Murathan  and
      Mu{\~n}oz S{\'a}nchez, Ricardo  and
      Volodina, Elena  and
      {\"O}stling, Robert},
    editor = "Mu{\~n}oz S{\'a}nchez, Ricardo  and
      Alfter, David  and
      Volodina, Elena  and
      Kallas, Jelena",
    booktitle = "Proceedings of the 14th Workshop on Natural Language Processing for Computer Assisted Language Learning",
    month = mar,
    year = "2025",
    address = "Tallinn, Estonia",
    publisher = "University of Tartu Library",
    url = "https://aclanthology.org/2025.nlp4call-1.1/",
    pages = "1--33",
    ISBN = "978-9908-53-112-0"
}

@inproceedings{belay-etal-2026-afrilangtutor,
    title = "{AFRILANGTUTOR}: Advancing Language Tutoring and Culture Education in Low-Resource Languages with Large Language Models",
    author = "Belay, Tadesse Destaw  and
      Nahin, Shahriar Kabir  and
      Azime, Israel Abebe  and
      Monjur, Ocean  and
      Rei, Marek  and
      Biemann, Chris  and
      Muhammad, Shamsuddeen Hassan  and
      Yimam, Seid Muhie  and
      Chhabra, Anshuman",
    editor = "Lee, Hung-Yi  and
      Dev, Sunipa  and
      Li, Jessy  and
      Elliott, Desmond",
    booktitle = "Findings of the {A}ssociation for {C}omputational {L}inguistics: {EMNLP} 2026",
    month = oct,
    year = "2026",
    address = "Budapest, Hungary",
    publisher = "Association for Computational Linguistics",
    url = "https://aclanthology.org/2026.findings-emnlp.546/",
    doi = "10.18653/2026.findings-emnlp.546",
    pages = "11499--11518",
    ISBN = "979-8-89176-462-0"
}

@misc{mcgiff2025overcomingdatascarcitygenerative,
      title={Overcoming Data Scarcity in Generative Language Modelling for Low-Resource Languages: A Systematic Review}, 
      author={Josh McGiff and Nikola S. Nikolov},
      year={2025},
      eprint={2505.04531},
      archivePrefix={arXiv},
      primaryClass={cs.CL},
      url={https://arxiv.org/abs/2505.04531}, 
}

@article{jumelet-etal-2026-multiblimp,
    title = "{M}ulti{BL}i{MP} 1.0: A Massively Multilingual Benchmark of Linguistic Minimal Pairs",
    author = "Jumelet, Jaap  and
      Weissweiler, Leonie  and
      Nivre, Joakim  and
      Bisazza, Arianna",
    journal = "Transactions of the Association for Computational Linguistics",
    volume = "14",
    year = "2026",
    address = "Cambridge, MA",
    publisher = "MIT Press",
    url = "https://aclanthology.org/2026.tacl-1.10/",
    doi = "10.1162/tacl.a.600",
    pages = "193--216"
}

@inproceedings{song-etal-2024-gee,
    title = "{GEE}! Grammar Error Explanation with Large Language Models",
    author = "Song, Yixiao  and
      Krishna, Kalpesh  and
      Bhatt, Rajesh  and
      Gimpel, Kevin  and
      Iyyer, Mohit",
    editor = "Duh, Kevin  and
      Gomez, Helena  and
      Bethard, Steven",
    booktitle = "Findings of the {A}ssociation for {C}omputational {L}inguistics: {NAACL} 2024",
    month = jun,
    year = "2024",
    address = "Mexico City, Mexico",
    publisher = "Association for Computational Linguistics",
    url = "https://aclanthology.org/2024.findings-naacl.49/",
    doi = "10.18653/v1/2024.findings-naacl.49",
    pages = "754--781"
}

@inproceedings{davis-etal-2024-prompting,
    title = "Prompting open-source and commercial language models for grammatical error correction of {E}nglish learner text",
    author = "Davis, Christopher  and
      Caines, Andrew  and
      Andersen, {\O}istein E.  and
      Taslimipoor, Shiva  and
      Yannakoudakis, Helen  and
      Yuan, Zheng  and
      Bryant, Christopher  and
      Rei, Marek  and
      Buttery, Paula",
    editor = "Ku, Lun-Wei  and
      Martins, Andre  and
      Srikumar, Vivek",
    booktitle = "Findings of the {A}ssociation for {C}omputational {L}inguistics: {ACL} 2024",
    month = aug,
    year = "2024",
    address = "Bangkok, Thailand",
    publisher = "Association for Computational Linguistics",
    url = "https://aclanthology.org/2024.findings-acl.711/",
    doi = "10.18653/v1/2024.findings-acl.711",
    pages = "11952--11967"
}

@article{10.1162/coli_a_00402,
    author = {de Marneffe, Marie-Catherine and Manning, Christopher D. and Nivre, Joakim and Zeman, Daniel},
    title = {Universal Dependencies},
    journal = {Computational Linguistics},
    volume = {47},
    number = {2},
    pages = {255-308},
    year = {2021},
    month = {07},
    issn = {0891-2017},
    doi = {10.1162/coli_a_00402},
    url = {https://doi.org/10.1162/coli_a_00402},
    eprint = {https://direct.mit.edu/coli/article-pdf/47/2/255/1938138/coli_a_00402.pdf},
}

@inproceedings{lynn-foster-2016-universal,
  title     = {Universal {D}ependencies for {I}rish},
  author    = {Lynn, Teresa and Foster, Jennifer},
  booktitle = {Proceedings of the Second Celtic Language Technology Workshop},
  month     = jul,
  year      = {2016},
  address   = {Paris, France},
  pages     = {79--92},
  url       = {https://doras.dcu.ie/23607/}
}

@inproceedings{mcgiff-etal-2026-irish,
    title = "{I}rish-{BL}i{MP}: A Linguistic Benchmark for Evaluating Human and Language Model Performance in a Low-Resource Setting",
    author = "Mcgiff, Josh  and
      Tran, Tung Khanh  and
      Mulcahy, William  and
      {\'O} Luin{\'i}n, D{\'a}ibhidh  and
      Dalzell, Jake  and
      N{\'i} Bhroin, R{\'o}is{\'i}n  and
      Burke, Adam  and
      O{'}Sullivan, Barry  and
      Nguyen, Hoang D.  and
      Nikolov, Nikola S.",
    editor = "Piperidis, Stelios  and
      Bel, N{\'u}ria  and
      van den Heuvel, Henk  and
      Ide, Nancy  and
      Krek, Simon  and
      Toral, Antonio",
    booktitle = "Proceedings of the Fifteenth Language Resources and Evaluation Conference",
    month = may,
    year = "2026",
    address = "Palma de Mallorca, Spain",
    publisher = "ELRA Language Resource Association",
    url = "https://aclanthology.org/2026.lrec-1.359/",
    doi = "10.63317/4krpnjca34as",
    pages = "4575--4586"
}

@misc{hu2021loralowrankadaptationlarge,
      title={LoRA: Low-Rank Adaptation of Large Language Models}, 
      author={Edward J. Hu and Yelong Shen and Phillip Wallis and Zeyuan Allen-Zhu and Yuanzhi Li and Shean Wang and Lu Wang and Weizhu Chen},
      year={2021},
      eprint={2106.09685},
      archivePrefix={arXiv},
      primaryClass={cs.CL},
      url={https://arxiv.org/abs/2106.09685}, 
}

@inproceedings{mcgiff-nikolov-2026-semiadapt,
    title = "{S}emi{A}dapt: Semi-Supervised and Efficient {L}o{RA}-Based Domain Adaptation for Low-Resource {I}rish Machine Translation with Transformers",
    author = "Mcgiff, Josh  and
      Nikolov, Nikola S.",
    editor = "Piperidis, Stelios  and
      Bel, N{\'u}ria  and
      van den Heuvel, Henk  and
      Ide, Nancy  and
      Krek, Simon  and
      Toral, Antonio",
    booktitle = "Proceedings of the Fifteenth Language Resources and Evaluation Conference",
    month = may,
    year = "2026",
    address = "Palma de Mallorca, Spain",
    publisher = "ELRA Language Resource Association",
    url = "https://aclanthology.org/2026.lrec-1.801/",
    doi = "10.63317/2gfkah2nq6uv",
    pages = "10208--10220"
}

@misc{mcgiff2026autoadaptautomaticdomaindiscovery,
      title={AutoAdapt: Automatic Domain Discovery Enables Low-Cost Extensibility}, 
      author={Josh McGiff and Salma Mekaoui and Robert Shanahan and Nikola S. Nikolov},
      year={2026},
      eprint={2610.10349},
      archivePrefix={arXiv},
      primaryClass={cs.LG},
      url={https://arxiv.org/abs/2610.10349}, 
}

@inproceedings{mechura-2014-irish,
    title = "{I}rish National Morphology Database: a high-accuracy open-source dataset of {I}rish words",
    author = "M{\v{e}}chura, Michal Boleslav",
    editor = "Judge, John  and
      Lynn, Teresa  and
      Ward, Monica  and
      {\'O} Raghallaigh, Brian",
    booktitle = "Proceedings of the First {C}eltic Language Technology Workshop",
    month = aug,
    year = "2014",
    address = "Dublin, Ireland",
    publisher = "Association for Computational Linguistics and Dublin City University",
    url = "https://aclanthology.org/W14-4607/",
    doi = "10.3115/v1/W14-4607",
    pages = "50--54"
}

@inproceedings{qi-etal-2020-stanza,
    title = "{S}tanza: A Python Natural Language Processing Toolkit for Many Human Languages",
    author = "Qi, Peng  and
      Zhang, Yuhao  and
      Zhang, Yuhui  and
      Bolton, Jason  and
      Manning, Christopher D.",
    editor = "Celikyilmaz, Asli  and
      Wen, Tsung-Hsien",
    booktitle = "Proceedings of the 58th Annual Meeting of the {A}ssociation for {C}omputational {L}inguistics: System Demonstrations",
    month = jul,
    year = "2020",
    address = "Online",
    publisher = "Association for Computational Linguistics",
    url = "https://aclanthology.org/2020.acl-demos.14/",
    doi = "10.18653/v1/2020.acl-demos.14",
    pages = "101--108"
}

@article{10.1162/tacl_a_00321,
    author = {Warstadt, Alex and Parrish, Alicia and Liu, Haokun and Mohananey, Anhad and Peng, Wei and Wang, Sheng-Fu and Bowman, Samuel R.},
    title = {BLiMP: The Benchmark of Linguistic Minimal Pairs for English},
    journal = {Transactions of the Association for Computational Linguistics},
    volume = {8},
    pages = {377-392},
    year = {2020},
    month = {07},
    issn = {2307-387X},
    doi = {10.1162/tacl_a_00321},
    url = {https://doi.org/10.1162/tacl_a_00321},
    eprint = {https://direct.mit.edu/tacl/article-pdf/doi/10.1162/tacl_a_00321/1923697/tacl_a_00321.pdf},
}

@article{Kipper2008,
  author    = {Kipper, Karin and Korhonen, Anna and Ryant, Neville and Palmer, Martha},
  title     = {A large-scale classification of {E}nglish verbs},
  journal   = {Language Resources and Evaluation},
  year      = {2008},
  month     = mar,
  volume    = {42},
  number    = {1},
  pages     = {21--40},
  issn      = {1572-8412},
  doi       = {10.1007/s10579-007-9048-2},
  url       = {https://doi.org/10.1007/s10579-007-9048-2}
}

@inproceedings{silveira-etal-2014-gold,
    title = "A Gold Standard Dependency Corpus for {E}nglish",
    author = "Silveira, Natalia  and
      Dozat, Timothy  and
      de Marneffe, Marie-Catherine  and
      Bowman, Samuel R.  and
      Connor, Miriam  and
      Bauer, John  and
      Manning, Chris",
    editor = "Calzolari, Nicoletta  and
      Choukri, Khalid  and
      Declerck, Thierry  and
      Loftsson, Hrafn  and
      Maegaard, Bente  and
      Mariani, Joseph  and
      Moreno, Asuncion  and
      Odijk, Jan  and
      Piperidis, Stelios",
    booktitle = "Proceedings of the Ninth International Conference on Language Resources and Evaluation ({LREC}'14)",
    month = may,
    year = "2014",
    address = "Reykjavik, Iceland",
    publisher = "European Language Resources Association (ELRA)",
    url = "https://aclanthology.org/L14-1067/",
    pages = "2897--2904"
}

@article{Zeldes2017,
  author   = {Zeldes, Amir},
  title    = {The {GUM} corpus: creating multilayer resources in the classroom},
  journal  = {Language Resources and Evaluation},
  year     = {2017},
  month    = sep,
  volume   = {51},
  number   = {3},
  pages    = {581--612},
  issn     = {1574-0218},
  doi      = {10.1007/s10579-016-9343-x},
  url      = {https://doi.org/10.1007/s10579-016-9343-x}
}

\appendix
\clearpage

\onecolumn
\section{Additional UDGames Evaluation}

\label{sec:appendix}

\begin{table*}[h]
\centering\tiny
\begin{tabular}{@{}l p{4.2cm} p{4.6cm} p{3.2cm} c c@{}}
\toprule
Phenomenon & Pair (grammatical / *ungrammatical) & UDGames & Gramadóir & L1 & L2 \\
\midrule
Verbal morph. & Cá bhfacamar cheana é? / *Cá fhacamar cheana é? & OK  After \textit{Cá} a word beginning with \textit{f} is eclipsed; \textit{fhacamar} shows lenition. & OK  URU: Eclipsis missing & FP & FP \\
Nouns \& cases & Is míbhuntáiste é sin. / *Is míbhuntáiste í sin. & OK  \textit{míbhuntáiste} is masculine, so the pronoun is \textit{é}, not \textit{í}. & M\ (no message) & OK  & FP \\
Adjectives & Is misniúil an duine é. / *Is misniúil duine é. & OK  With the copula an adjective predicate comes first and the noun has its article. & M\ (no message) & FP & OK  \\
Pronouns & Dúirt sé go raibh do veidhlín ansin. / *\dots{} do vheidhlín \dots & OK  \textit{vheidhlín}: \textit{v} does not lenite. & OK  GRAM: possibly a foreign word & OK  & FP \\
Articles & ag an eispéireas / *ag an t-eispéireas & OK  After \textit{ag an} a vowel takes no mutation; shows \textit{t}-prefix. & OK  NITEE: unnecessary prefix /t/ & M & FP \\
Numbers & Fiche duine / *Fiche dhuine & OK  After \textit{Fiche} a word beginning with \textit{d} takes no mutation (soft). & OK  NISEIMHIU: unnecessary lenition & M & OK  \\
Copula \& \textit{bí} & B'é Darren a bhí istigh ann. / *B'é Darren a raibh istigh ann. & OK  A relative clause with \textit{Darren} as subject takes \textit{a bhí}, not \textit{a raibh}. & FP\ CAIGHDEAN on both sentences & M & OK  \\
Clause structure & D’fhanamar go dtí nach raibh \dots{} / *D’fhanamar go nach raibh \dots & OK  \textit{go} and \textit{nach} do not go together. & M\ (no message) & M & FP \\
Questions & Íosfainn an béile, nach n-íosfainn? / *\dots{} an n-íosfainn? & FP\ A vowel-initial conditional takes \textit{d'} (on the grammatical sentence). & FP\ PREFIXD on both sentences & M & FP \\
Discourse & Is sibhse a chuaigh ar an turas linn. / *Is iad a chuaigh ar an turas linn. & M\ (no rule fires) & M\ (no message) & FP+M & FP+M \\
Adverbs & Siúlann sí lasmuigh de ghnáth. / *\dots{} go gnáth. & FP\ After \textit{de} a word beginning with \textit{g} is lenited. & FP\ SEIMHIU: lenition missing & M & FP+M \\
\bottomrule
\end{tabular}
\caption{This error analysis table presents the grammar checking results for a random set of validation minimal pairs. OK: both right. FP: the grammatical sentence is flagged. M: the ungrammatical sentence is missed. L1: Llama-3-8B-Instruct, single sentence; L2: forced choice, right in both orders.}
\label{tab:examples}
\end{table*}
\begin{table*}[h]
\centering
\small
\setlength{\tabcolsep}{4pt}
\begin{tabular}{l cccc c @{\hspace{12pt}} cccc c}
\toprule
 & \multicolumn{5}{c}{\textbf{Dev}} & \multicolumn{5}{c}{\textbf{Val}} \\
\cmidrule(lr){2-6} \cmidrule(lr){7-11}
\textbf{System} & Orig. & $-$amb. & $-$lab.\ err. & $+$swap & FP valid & Orig. & $-$amb. & $-$lab.\ err. & $+$swap & FP valid \\
\midrule
UDGames v1 (built on dev)        & 86.5 & 96.7 & 99.2 & 98.9 & 1.4  & 58.7 & 67.9 & 70.0 & 69.4 & 7.5  \\
UDGames v2 (val-informed)        & 85.4 & 95.5 & 98.0 & 97.7 & 2.3  & 72.6 & 83.9 & 86.6 & 85.8 & 2.8  \\
Gramad\'oir, all messages        & 47.5 & 52.2 & 53.4 & 53.4 & 17.1 & 45.9 & 52.2 & 53.9 & 53.4 & 17.1 \\
Gramad\'oir, grammar only        & 35.4 & 38.6 & 39.3 & 39.2 & 6.1  & 32.0 & 36.6 & 37.8 & 37.4 & 4.4  \\
Llama-3-8B, single               & 16.6 & 16.0 & 16.4 & 16.3 & 49.2 & 20.5 & 21.4 & 22.1 & 21.9 & 48.8 \\
Llama-3-8B, forced (both orders) & 34.6 & 34.9 & 35.2 & 34.9 & 65.2 & 34.7 & 33.9 & 34.1 & 34.2 & 65.1 \\
\midrule
Pairs                            & 755  & 674  & 657  & 661  & 738  & 259  & 224  & 217  & 219  & 252  \\
\bottomrule
\end{tabular}
\caption{Pair accuracy (\%) on Irish BLiMP after the manual label review. $-$amb.: ambiguous, semantic-only and
non-minimal pairs removed. $-$lab.\ err.: pairs with a label error or swapped labels also removed. $+$swap: swapped
pairs restored with their labels inverted. FP valid: grammatical sentences flagged, excluding label-error and swapped
pairs. Only the rule bank's failures were reviewed, so the adjusted scores are upper bounds that favour it.}
\label{tab:label-review}
\end{table*}


\end{document}